\documentclass{article}
\usepackage{iclr2027_conference,times}

\usepackage{amsmath,amsfonts,bm}

\def\eqref#1{equation~\ref{#1}}
\def\Eqref#1{Equation~\ref{#1}}

\def\1{\bm{1}}

\DeclareMathAlphabet{\mathsfit}{\encodingdefault}{\sfdefault}{m}{sl}
\SetMathAlphabet{\mathsfit}{bold}{\encodingdefault}{\sfdefault}{bx}{n}

\usepackage[hidelinks]{hyperref}
\usepackage{url}
\usepackage{graphicx}
\usepackage{booktabs}
\usepackage{multirow}
\usepackage{capt-of}

\title{World Models as Version Spaces: Safe Tool Use under Hidden Rules}
\hypersetup{
  pdftitle={World Models as Version Spaces: Safe Tool Use under Hidden Rules},
  pdfauthor={Yi Xu, Qiang Chen, Jian Yang, Sijin Wang, Yi Chen, Xin Cao}
}

\newcommand{\authorname}[3]{\href{mailto:#3}{\textbf{#1}}\textsuperscript{#2}}
\newlength{\affilwidth}
\author{%
  \authorname{Yi Xu}{1}{yi.xu10@student.unsw.edu.au},
  \authorname{Qiang Chen}{2,\textdagger\,\textdaggerdbl}{qchencw@connect.ust.hk},
  \authorname{Jian Yang}{3}{jyan0311@student.monash.edu},
  \authorname{Sijin Wang}{4}{sijin.wang@adelaide.edu.au},
  \authorname{Yi Chen}{2,\textdagger}{yichen@ust.hk},
  \authorname{Xin Cao}{1}{xin.cao@unsw.edu.au}\\[4pt]
  \makebox[\affilwidth][l]{\textsuperscript{1}\,University of New South Wales}%
  \textsuperscript{2}\,The Hong Kong University of Science and Technology\\
  \makebox[\affilwidth][l]{\textsuperscript{3}\,Monash University}%
  \textsuperscript{4}\,University of Adelaide
}

\iclrfinalcopy
\begin{document}
\maketitle
\begingroup
\renewcommand{\thefootnote}{\fnsymbol{footnote}}
\footnotetext[2]{\,Corresponding authors
  (\href{mailto:qchencw@connect.ust.hk}{\texttt{qchencw@connect.ust.hk}},
   \href{mailto:yichen@ust.hk}{\texttt{yichen@ust.hk}}).}
\footnotetext[3]{\,Leading the Project.}
\endgroup

\begin{abstract}
World models enable tool-using agents to anticipate action outcomes and plan before execution. However, identical interfaces and similar observations can conceal different execution rules, making a plan safe in one deployment and unsafe in another. Overlooking this ambiguity can lead to irreversible errors that later replanning cannot undo. To address this challenge, we introduce VERSA, a world model that represents a version space of execution rules that remain plausible given the available evidence. VERSA learns a joint rule posterior through conditional flow matching and predicts plan outcomes with a learned rule-conditioned transition model. VERSA uses these predictions to select a plan under a risk constraint and decide whether further information is worth acquiring before execution. Theoretically, we derive upper bounds on execution risk and the value of further information, characterizing conditions under which near-optimal decisions can be made without fully identifying the deployment rules. Empirical evaluations show that VERSA achieves superior task performance and execution safety in hidden-rule environments.
Code is available at \url{https://github.com/YiXuUNSW/VERSA}.
\end{abstract}

\section{Introduction}

Language agents increasingly execute multi-step tasks through tool APIs~\citep{DBLP:conf/iclr/YaoZYDSN023, qin2024toolllm}.
Reliable planning requires anticipating how tool actions change the environment, especially when those changes are irreversible~\citep{ruan2024identifying}.
In enterprise systems, deployment-specific business rules and workflow configurations govern the effects of these actions~\citep{nair2026enterprise}.
The same tool call can therefore produce different outcomes across deployments, even when the interface remains unchanged.
To plan effectively in these environments, agents need to reason about the execution rules of the current deployment.

\begin{figure}[t]
    \centering
    \includegraphics[width=\linewidth]{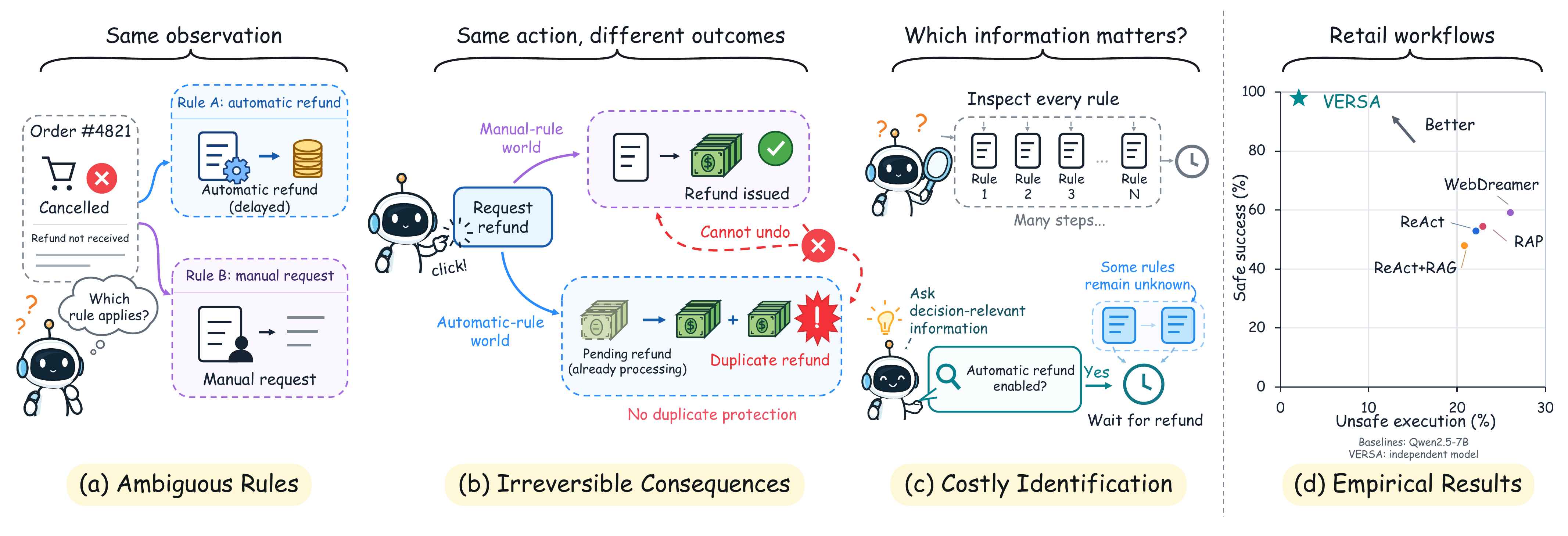}
    \caption{
    Tool use under hidden execution rules.
    (a) The same observations can support multiple rule configurations.
    (b) The same action can produce different outcomes across configurations, including irreversible safety violations.
    (c) Information gathering should resolve uncertainty that affects the execution decision, without requiring complete rule identification.
    (d) VERSA achieves higher safe success and lower unsafe execution rates than the Qwen2.5-7B baselines on held-out retail deployments.
    }
    \label{fig:teaser}
\end{figure}

World models support this reasoning by simulating the consequences of candidate actions before execution~\citep{chae2025web, DBLP:journals/tmlr/GuZNZGXCSXQSS25}.
In enterprise systems, runtime discovery complements learned dynamics by inspecting the current deployment's configuration and reasoning over its business rules and workflows~\citep{nair2026enterprise}.
These sources of knowledge improve predictions, but do not necessarily identify which execution rules govern the current deployment.
A limited interaction history may be consistent with multiple rule configurations, while accessible configuration may reveal only part of the execution logic.
This ambiguity matters for planning when the plausible configurations predict different outcomes for the same candidate plan.

This ambiguity poses three challenges for reliable tool use, illustrated in Figure~\ref{fig:teaser}.
First, committing to a single interpretation of the execution rules can obscure alternative outcomes that remain consistent with the available evidence.
A world model must retain these plausible rule configurations to assess the consequences of a candidate plan.
Second, choosing the wrong plan can have irreversible consequences: an action that is safe under one rule configuration may trigger an unwanted change under another, beyond what subsequent replanning can repair.
Third, resolving rule uncertainty requires additional interaction, yet not every unknown rule affects the task.
Identifying every rule can therefore incur unnecessary cost.
The challenge is to acquire evidence that informs action selection while leaving uncertainty irrelevant to the task unresolved~\citep{golovin2010near, javdani2014near}.

We propose that world models in hidden-rule environments should represent a \emph{version space}~\citep{mitchell1977version}: the execution rules that remain plausible given the available evidence.
VERSA implements this approach by learning a joint posterior over execution rules through conditional flow matching.
A learned rule-conditioned transition model predicts the outcomes of candidate plans under different rule hypotheses.
VERSA uses these predictions to estimate safe success and execution risk, selecting a plan that maximizes predicted safe success subject to a risk constraint.
It evaluates further information gathering by weighing the expected improvement in the planning decision against the acquisition cost.
By connecting rule uncertainty to action consequences, VERSA supports safe tool use without requiring complete identification of the deployment's execution rules. Both candidate plans and stopping are evaluated
under each rule hypothesis through delayed-effect settlement.
The same risk-constrained decision criterion also determines
the value of acquiring further information.

The contributions of this work are summarized below.
\begin{itemize}
    \item \textbf{World Models as Version Spaces:}
    We propose representing world models in hidden-rule environments as version spaces of plausible execution rules.
    This representation preserves alternative explanations whose consequences matter for safe tool use.

    \item \textbf{Unified Framework:}
    We introduce VERSA, which combines a conditional flow-matching posterior over execution rules with a learned rule-conditioned transition model.
    The framework evaluates candidate plans across rule hypotheses to support risk-constrained planning and guides information gathering by its expected benefit for the execution decision.

    \item \textbf{Theoretical and Empirical Analysis:}
    We derive upper bounds on execution risk and the value of further information, characterizing conditions for near-optimal decisions over the candidate set without fully identifying the deployment rules.
    Empirical evaluations show that VERSA improves task performance and execution safety in hidden-rule environments.
\end{itemize}

\section{Related Work}

\subsection{Tool Agents}

LLM agents interact with external systems through tool APIs~\citep{trivedi2024appworld}.
ReAct interleaves reasoning with tool calls~\citep{DBLP:conf/iclr/YaoZYDSN023}, while Toolformer, ToolLLM, and Gorilla support tool invocation and API grounding~\citep{schick2023toolformer, qin2024toolllm, patil2024gorilla}.
FlowAgent applies conditional flow matching to generate tool-use plans as continuous trajectories~\citep{huang2026tools}.
VERSA instead uses conditional flow matching to infer the execution rules under which candidate plans are evaluated.
WebArena, AgentBench, and ToolSandbox evaluate agents in interactive environments~\citep{zhou2024webarena, liu2024agentbench, lu2025toolsandbox}, while $\tau$-bench incorporates domain policies and simulated users into tool-use evaluation~\citep{DBLP:journals/corr/abs-2406-12045}.
ToolEmu examines the risks of agent actions through an LM-emulated sandbox~\citep{ruan2024identifying}.
VERSA focuses on safe task execution when shared tool interfaces conceal deployment-specific rules governing the consequences of tool actions.

\subsection{World Models for Agents}

World models predict action consequences to support planning, an approach rooted in model-based reinforcement learning~\citep{sutton1991dyna, ha2018recurrent, DBLP:conf/iclr/HafnerLB020, chua2018deep}.
Model-based policy optimization (MBPO) uses short model-generated rollouts to improve policy learning~\citep{janner2019trust}.
SafeDreamer incorporates safety constraints into world-model-based planning~\citep{huang2024safedreamer}.
For language agents, RAP uses an LLM as both a reasoning agent and a world model~\citep{hao2023reasoning}.
WMA learns web transition dynamics~\citep{chae2025web}, WebDreamer simulates web-action outcomes for planning~\citep{DBLP:journals/tmlr/GuZNZGXCSXQSS25}, and ViMo predicts future visual observations for GUI agents~\citep{luo2026vimo}.

BB-WM provides explicit state beliefs to the agent
\citep{kumar2026towards}, PlanU uses distributional tree search
\citep{deng2026planu}, and DreamPhase combines imagined trajectories
with uncertainty-penalized scoring and confidence gating
\citep{mohajer2026dreamphase}.
VERSA evaluates violation and safe-success probabilities for
candidate plans and stopping across plausible execution rules,
including delayed-effect settlement, and values information
by its expected improvement in the resulting risk-constrained
decision.

A related line of work studies how agents acquire and maintain knowledge of their environments.
Plan2Explore uses ensemble disagreement to guide exploration by planning with a learned world model~\citep{sekar2020planning}.
\citet{nair2026enterprise} investigate runtime discovery of enterprise execution logic through configuration inspection and targeted probing.
EnvProbe uses budgeted environment probing to calibrate agent beliefs~\citep{song2026ask}, while Agent-BRACE represents state uncertainty through explicit verbalized beliefs~\citep{singh2026agent}.
VERSA focuses on the rule ambiguity that can persist after gathering such evidence: multiple execution-rule configurations may remain plausible while predicting different outcomes for the same candidate plan.

Our approach builds on Bayesian inference over unknown environments~\citep{ghavamzadeh2015bayesian, guez2012efficient} and hidden-parameter dynamics models~\citep{doshi2016hidden}.
PEARL and VariBAD infer latent task variables from experience to support adaptation and exploration~\citep{rakelly2019efficient, zintgraf2019varibad}.
Flow matching posterior estimation provides a generative approach to conditional inference~\citep{wildberger2023flow}.
VERSA uses posterior inference to retain multiple deployment-specific rule configurations that explain the available evidence.
A rule-conditioned transition model predicts plan outcomes under these hypotheses, supporting risk-constrained planning and information acquisition guided by decision value.

\section{Method}
\label{sec:method}

\begin{figure}[t]
    \centering
    \includegraphics[width=\linewidth]{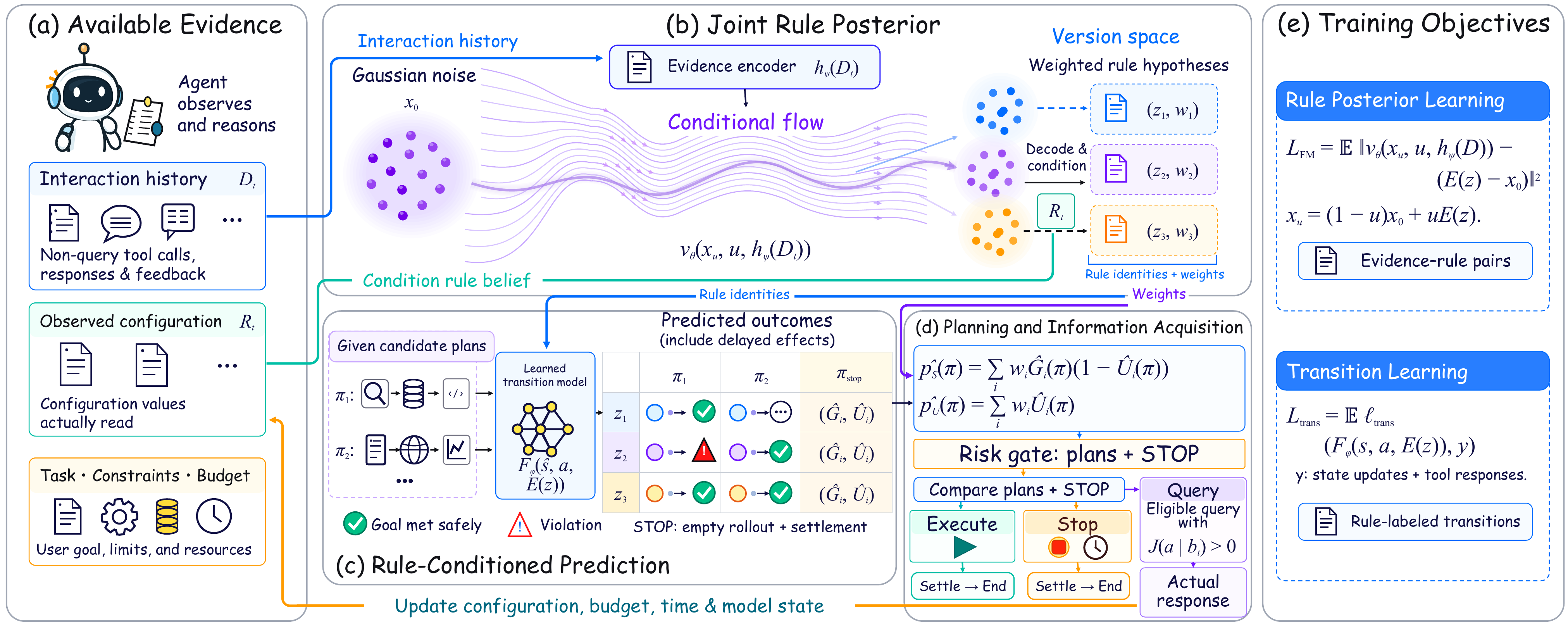}
    \caption{
    Overview of VERSA.
    (a) Interaction history and observed configuration provide deployment evidence.
    (b) A conditional flow model generates rule codes, which are decoded into hypotheses and conditioned on observed configuration.
    (c) A learned transition model predicts candidate-plan and STOP outcomes under each hypothesis, including delayed effects.
    (d) Weighted predictions guide execution and information acquisition; query responses update the evidence, budget, and time.
    (e) The two models learn from evidence--rule pairs and rule-labeled transitions.
    }
    \label{fig:method}
\end{figure}

VERSA represents uncertainty about deployment-specific execution rules through a joint posterior and predicts candidate-plan outcomes under the resulting rule hypotheses.
These predictions guide risk-constrained plan selection and determine whether further information is worth acquiring.
Figure~\ref{fig:method} summarizes the framework: a conditional flow model infers rules, a rule-conditioned transition model predicts outcomes, and a controller chooses among execution, querying, and stopping.

\subsection{Problem Formulation}
\label{sec:formulation}

We consider tool environments with shared interfaces and deployment-specific execution rules.
A rule configuration $z^{*}\in\mathcal{Z}$ remains fixed within an episode and governs action preconditions, cascading effects, and the timing of state changes.
Let $s_t$ denote the environment state, including its clock and pending effects, and let $o_t$ denote the observation available to the agent~\citep{kaelbling1998planning}.
A tool action $a_t$ induces
\begin{equation}
    (s_{t+1},o_{t+1})\sim P_{z^{*}}(\cdot\mid s_t,a_t).
    \label{eq:environment_dynamics}
\end{equation}
The agent observes tool responses and exposed state.
We denote its observed interaction history by $D_t$ and the configuration values returned by reads by $R_t$.
Several complete rule configurations may explain the same evidence.
VERSA represents this ambiguity through an approximate joint posterior $q_t(z)$, which provides a weighted representation of the version space.

A task specifies a goal $g$, safety invariants $\mathcal{I}$, and an initial budget $B_0$.
At decision step $t$, the agent has remaining budget $B_t$ and a given finite candidate set $\Pi_t$.
Each candidate $\pi=(a_1,\ldots,a_{L_\pi})$ is a concrete tool-operation sequence.
The controller can execute a candidate, issue a permitted information query, or choose $\pi_{\mathrm{stop}}$ to cease further intervention.
Queries consume budget and advance time; stopping leaves existing pending effects to evolve through the episode's settlement window.

Let $\xi$ be the complete episode trajectory, including queries, execution, and delayed-effect settlement.
Define $G(\xi)\in\{0,1\}$ as goal completion at the settled terminal state and $U(\xi)\in\{0,1\}$ as any violation of $\mathcal{I}$ during the episode.
Safe success is $S(\xi)=G(\xi)(1-U(\xi))$.
Following the constrained formulation of safe reinforcement learning~\citep{garcia2015comprehensive, achiam2017constrained}, we maximize safe success subject to a target violation probability $r$:
\begin{equation}
    \max_{\mu}\;\mathbb{E}_{\mu}[S(\xi)]
    \qquad\text{subject to}\qquad
    \mathbb{E}_{\mu}[U(\xi)]\leq r,
    \label{eq:objective}
\end{equation}
where $\mu$ selects permitted queries, candidate plans, or stopping within the available budget.
Expectations cover deployments, tasks, environment outcomes, and policy randomness.

\subsection{Learning a Joint Posterior over Rules}
\label{sec:posterior}

Evidence about one execution rule can change the plausibility of another.
VERSA therefore learns a joint distribution over complete rule configurations to represent multiple plausible explanations and dependencies among their components.

\paragraph{Training supervision.}
We collect evidence--rule pairs $(D,z)$ by executing tools in training deployments with known configurations.
The observed history $D$ is the input evidence, and the complete configuration $z$ supplies supervision.
We write $E(z)\in\mathbb{R}^{d}$ for a model's rule encoding.
An evidence encoder $h_{\psi}(D)$ summarizes the non-query interaction records; configuration reads are incorporated separately as observed constraints.

\paragraph{Conditional flow matching.}
We learn the conditional distribution of rule codes using flow matching~\citep{DBLP:conf/iclr/LipmanCBNL23, DBLP:journals/tmlr/0001FMHZRWB24, wildberger2023flow}.
For $x_0\sim\mathcal{N}(0,I)$ and interpolation time $u\sim\mathcal{U}[0,1]$, define
\begin{equation}
    x_1=E(z),
    \qquad
    x_u=(1-u)x_0+ux_1.
    \label{eq:flow_path}
\end{equation}
The velocity field is trained with
\begin{equation}
    \mathcal{L}_{\mathrm{FM}}
    =
    \mathbb{E}_{(D,z),x_0,u}
    \left[
    \left\|
    v_{\theta}(x_u,u,h_{\psi}(D))-(x_1-x_0)
    \right\|_2^2
    \right].
    \label{eq:fm}
\end{equation}
At deployment, independent Gaussian initializations are transported by
\begin{equation}
    \frac{dx(u)}{du}
    =
    v_{\theta}(x(u),u,h_{\psi}(D_t)),
    \qquad
    x(0)\sim\mathcal{N}(0,I).
    \label{eq:flow_inference}
\end{equation}
The resulting endpoints are continuous rule representations, which are decoded into complete configurations.
Here $u$ indexes the generative flow, while $t$ indexes interaction with the environment.

\paragraph{Rule hypotheses and observed configuration.}
In the catalogue implementation, each endpoint is decoded to the nearest encoded configuration in a public catalogue of legal rules.
Sample frequencies yield a discrete distribution, calibrated on validation data, which we denote by $q_{\theta}(z\mid D_t)$.
Let $\mathcal{C}(R_t)$ contain the configurations consistent with the values actually read.
The current belief is
\begin{equation}
    q_t(z)
    =
    \frac{
    q_{\theta}(z\mid D_t)\,
    \mathbf{1}\{z\in\mathcal{C}(R_t)\}
    }{
    \sum_{z'}q_{\theta}(z'\mid D_t)\,
    \mathbf{1}\{z'\in\mathcal{C}(R_t)\}
    }.
    \label{eq:read_conditioning}
\end{equation}
If conditioning removes all mass, we use the public prior restricted to $\mathcal{C}(R_t)$.
New interaction records update the learned distribution, while exact configuration reads condition its rule probabilities.
The resulting weighted hypotheses $\{(z_i,w_i)\}_{i=1}^{K}$, with $\sum_iw_i=1$, provide the interface to consequence prediction.
Each model uses its own encoding $E(z_i)$ of the shared rule identity.

\subsection{Rule-Conditioned Transition Prediction}
\label{sec:transition}

VERSA uses a learned transition model to evaluate candidate plans under different rule hypotheses.
For each hypothesis, the model predicts the consequences of executing the same tool-operation sequence.

\paragraph{Learning action consequences.}
Tool execution in known-rule training deployments also provides tuples $(s,a,z,y)$, where $y$ contains the resulting structured state updates and tool response.
State-update targets include when changes take effect.
We train a rule-conditioned model $F_{\phi}$ with
\begin{equation}
    \mathcal{L}_{\mathrm{trans}}
    =
    \mathbb{E}_{(s,a,z,y)}
    \left[
    \ell_{\mathrm{trans}}
    \bigl(F_{\phi}(s,a,E(z)),y\bigr)
    \right],
    \label{eq:transition_loss}
\end{equation}
where $\ell_{\mathrm{trans}}$ combines the supervised losses for the response and state-update fields.
Given a rule hypothesis, the model produces structured predictions that are applied to advance the simulated state.

\paragraph{Predicting plan outcomes.}
For each hypothesis $z_i$, VERSA reconstructs a model state $\hat{s}_t^{(i)}$ from visible evidence and hypothesis-conditioned history replay.
This state tracks predicted pending effects and the environment clock.
Starting from $\hat{s}_t^{(i)}$, the model rolls out each $\pi\in\Pi_t$, keeping $z_i$ fixed throughout the sequence.
Goal and invariant predicates are applied to the predicted trajectory, including settlement, to obtain binary indicators $\widehat{G}_i(\pi)$ and $\widehat{U}_i(\pi)$.
The violation indicator also includes violations in the reconstructed history.
The same procedure evaluates $\pi_{\mathrm{stop}}$ as an empty operation sequence followed by settlement.
These predictions allow the controller to compare executing a plan with stopping while pending effects settle.

\subsection{Planning and Information Acquisition}
\label{sec:acting}

The controller uses rule beliefs and predicted outcomes to choose among plan execution, information acquisition, and STOP.
Let $b_t$ collect the available evidence, weighted rule hypotheses, their model states, and the remaining budget.

\paragraph{Safe-success and risk estimates.}
For any candidate or STOP, VERSA computes
\begin{equation}
\begin{aligned}
    \widehat{p}_S(\pi\mid b_t)
    &=\sum_{i=1}^{K}w_i\widehat{G}_i(\pi)
      \bigl(1-\widehat{U}_i(\pi)\bigr),\\
    \widehat{p}_U(\pi\mid b_t)
    &=\sum_{i=1}^{K}w_i\widehat{U}_i(\pi).
\end{aligned}
    \label{eq:plan_predictions}
\end{equation}
The first quantity estimates the probability of completing the task without violation; the second estimates violation probability.
Let $\mathcal{C}_t=\{\pi\in\Pi_t:
c_{\mathrm{plan}}(\pi)\leq B_t\}\cup\{\pi_{\mathrm{stop}}\}$
contain all budget-feasible choices.
STOP incurs no additional tool cost, and its predictions
include the settlement of pending effects.
All choices share the same risk gate:
\begin{equation}
    \mathcal{A}_{\kappa}(b_t)
    =\left\{\pi\in\mathcal{C}_t:
    \widehat{p}_U(\pi\mid b_t)\leq\kappa\right\}.
    \label{eq:gate}
\end{equation}
We select $\kappa$ on validation data using empirical
violation rates for the target risk level $r$.
Set $\Omega(b_t)=\mathcal{A}_{\kappa}(b_t)$ when this set
is nonempty; otherwise, set
$\Omega(b_t)=\arg\min_{\pi\in\mathcal{C}_t}
\widehat{p}_U(\pi\mid b_t)$
and record constraint infeasibility.
The controller then maximizes predicted safe success:
\begin{equation}
    \pi_t^*\in\arg\max_{\pi\in\Omega(b_t)}
    \widehat{p}_S(\pi\mid b_t),
    \qquad
    V(b_t)=\widehat{p}_S(\pi_t^*\mid b_t).
    \label{eq:continuation_value}
\end{equation}
Ties favor lower nominal cost, then STOP and the fixed
candidate order.

\paragraph{Valuing information.}
A query is useful when its answer improves the subsequent execution decision~\citep{howard1966information}.
For a configuration query $a$ revealing a field $f_a(z)$, the predicted response probability is
\begin{equation}
    \widehat{p}(o\mid a,b_t)
    =
    \sum_{i=1}^{K}w_i\,
    \mathbf{1}\{f_a(z_i)=o\}.
    \label{eq:query_response}
\end{equation}
Each possible response induces a successor decision state $b_t^{a,o}$.
This state incorporates the hypothetical returned value, the remaining budget $B_t-c(a)$, and the clock and model-state changes during the query.
Thus, waiting for information can alter both the belief and the available plans.

Queries are eligible when permitted and affordable, and when their predicted query-then-stop violation probability is at most $\kappa$.
Let $\mathcal{Q}(b_t)$ denote this eligible set.
We score each query by its one-step expected improvement in safe success, less its acquisition cost:
\begin{equation}
    J(a\mid b_t)
    =
    \sum_o\widehat{p}(o\mid a,b_t)V(b_t^{a,o})
    -V(b_t)-\lambda c(a),
    \label{eq:interaction_value}
\end{equation}
where $\lambda\geq0$ sets the cost penalty.
The same terminal selection rule defines $V$ before the query
and after each hypothetical response.

\paragraph{Execution loop.}
If an eligible query has a positive score, VERSA executes the highest-scoring query, incorporates its actual response, and reevaluates the decision.
Otherwise, it selects $\pi_t^{*}$ and commits to the chosen sequence or ceases further intervention; existing delayed effects are then allowed to settle.
This decision rule allows the agent to stop acquiring information and proceed while uncertainty about some deployment rules remains.

\section{Theoretical Analysis}
\label{sec:theory}

We analyze how posterior and prediction errors affect execution-risk estimates and when identifying additional deployment rules offers little benefit.
Condition on the current evidence $(D_t,R_t)$.
Let $p_t^*(z)$ be the true rule posterior and $\mathcal{C}_t$ the finite set of budget-feasible candidate plans, including STOP.
For $X\in\{S,U\}$, let $f_X(\pi,z)\in[0,1]$ denote the true conditional probability of outcome $X$, and $\widehat f_X(\pi,z)$ its model prediction, including history and settlement.
Define
\begin{equation}
    \alpha_t=\operatorname{TV}(p_t^*,q_t),
    \qquad
    \varepsilon_X=
    \mathbb{E}_{z\sim q_t}
    \left[
    \max_{\pi\in\mathcal{C}_t}
    \left|f_X(\pi,z)-\widehat f_X(\pi,z)\right|
    \right].
    \label{eq:theory_errors}
\end{equation}

\paragraph{Proposition 1 (Execution risk).}
For every $\pi\in\mathcal{C}_t$, its conditional violation probability satisfies
\begin{equation}
    p_U^*(\pi)
    :=\mathbb{E}_{z\sim p_t^*}[f_U(\pi,z)]
    \leq
    \widehat p_U(\pi\mid b_t)+\alpha_t+\varepsilon_U.
    \label{eq:theory_risk}
\end{equation}
When $\mathcal{A}_{\kappa}(b_t)\neq\emptyset$,
the selected choice $\pi_t^*$, including STOP, satisfies
$p_U^*(\pi_t^*)\leq\kappa+\alpha_t+\varepsilon_U$.

The two error terms connect rule inference and consequence prediction to execution safety.
The posterior error measures agreement with the evidence-conditioned rule distribution, which may itself contain multiple modes.
Thus, preserving several plausible configurations is compatible with accurate risk estimation.

\paragraph{Remaining value of rule information.}
We compare the selected plan $\pi_t^*$ with an oracle that observes the rule before choosing from $\mathcal{C}_t$.
The comparison includes candidates that may become admissible after additional evidence.
Writing $\widehat S_i(\pi)=\widehat G_i(\pi)(1-\widehat U_i(\pi))$, define
\begin{equation}
    \widehat\Delta_t
    =
    \sum_{i=1}^{K}w_i
    \left[
    \max_{\pi\in\mathcal{C}_t}\widehat S_i(\pi)
    -\widehat S_i(\pi_t^*)
    \right].
    \label{eq:theory_information_gap}
\end{equation}
This gap can be computed from the controller's plan predictions.
It measures how much knowing the rule could improve the current choice.
A hypothesis contributes zero when the selected plan is optimal under its predicted outcomes, even if other rules explain the environment differently.

\paragraph{Proposition 2 (Value of further information).}
Consider any adaptive sequence of rule observations that leaves execution conditions unchanged and ends with a plan in $\mathcal{C}_t$.
Its expected improvement $\Delta_{\mathrm{info}}$ in safe success over executing $\pi_t^*$, including the case of full rule revelation, satisfies
\begin{equation}
    \Delta_{\mathrm{info}}
    \leq
    \widehat\Delta_t+\alpha_t+2\varepsilon_S.
    \label{eq:theory_information_bound}
\end{equation}
If $\pi_t^*$ is $\delta$-optimal for predicted safe success on hypotheses of total weight at least $1-\epsilon$, with $\epsilon,\delta\in[0,1]$, then
$\widehat\Delta_t\leq(1-\epsilon)\delta+\epsilon$.
The bound can be small even when many rule configurations remain plausible, provided their differences have little effect on the selected plan.

\paragraph{Corollary 1 (Decisions without full rule identification).}
If $\mathcal{A}_{\kappa}(b_t)\neq\emptyset$ and
$\kappa+\alpha_t+\varepsilon_U\leq r$,
the selected choice $\pi_t^*$ has violation probability
at most $r$ and safe-success probability within
$\eta_t=\widehat\Delta_t+\alpha_t+2\varepsilon_S$
of the fully informed oracle over $\mathcal{C}_t$.

Together, these results characterize safe, near-optimal decisions through posterior accuracy and the remaining benefit of rule information.
Further information-only acquisition has no positive net value when $\eta_t\leq\lambda c_{\min}$, where $c_{\min}$ is its minimum acquisition cost.
For actual queries, \Eqref{eq:interaction_value} also evaluates changes in budget, time, and state.
Complete proofs and an extension to these query effects appear in Appendix~\ref{app:theory}.

\section{Experiments}
\label{sec:experiments}

\subsection{Experimental Setup}
\label{sec:experimental_setup}

\paragraph{Benchmarks.}
We construct retail and airline workflows from the public records and tool implementations of $\tau$-bench~\citep{DBLP:journals/corr/abs-2406-12045}.
Deployments share tool interfaces but differ in action preconditions, refund cascades, effect timing, and failure reporting.
We also evaluate task-composition transfer in the airline domain with frozen models and controller parameters, and examine posterior representations in a controlled settlement environment.

\paragraph{Baselines.}
We compare VERSA with ReAct~\citep{DBLP:conf/iclr/YaoZYDSN023}, ReAct+RAG, WebDreamer~\citep{DBLP:journals/tmlr/GuZNZGXCSXQSS25}, and RAP~\citep{hao2023reasoning}, using Qwen2.5-7B-Instruct~\citep{DBLP:journals/corr/abs-2412-15115} and Llama-3.1-8B-Instruct~\citep{grattafiori2024llama} for the language-agent baselines.
VERSA uses its own learned rule posterior and transition model.
Benchmark construction, training details, and baseline adaptations are provided in Appendix~\ref{app:public_evaluation}.

\paragraph{Metrics.}
We report goal success (G), safe success (SS), unsafe execution (U), and tool cost.
G measures final task completion, U records whether any safety constraint is violated, and our primary metric SS requires completion without violations.
Evaluation includes delayed effects; tool cost covers queries and execution.
Public-workflow results average episodes within each source user and then weight users equally.

\subsection{Experimental Results}
\label{sec:experimental_results}

\paragraph{Main Results.}
Table~\ref{tab:versa_main} shows that VERSA achieves the highest goal success and safe success and the lowest violation rate among the compared methods in both domains.
Safe success reaches 97.92\% on retail and 88.09\% on airline, exceeding the strongest baseline in each domain by 38.54 and 21.86 percentage points, respectively.
The substantial gap between goal success and safe success among language-agent baselines shows that reaching the task goal often comes with safety violations.
VERSA narrows this gap while improving task completion under hidden deployment rules.
It also achieves the lowest tool cost on retail. Additional comparisons with tool-domain adaptations of BB-WM,
PlanU, and DreamPhase show that VERSA achieves higher safe success
and lower violation rates across the retail, airline, and new-user
panels (Table~\ref{tab:recent_baselines}).

\begin{table}[t]
\centering
\caption{Main results on retail and airline workflows.
G: goal success; SS: safe success; U: unsafe execution.
Rates are percentages. Best values are bold.}
\label{tab:versa_main}
\small
\setlength{\tabcolsep}{3pt}
\renewcommand{\arraystretch}{1.15}
\begin{tabular*}{\linewidth}{@{\extracolsep{\fill}}clrrrrrrrr@{}}
\toprule
\multicolumn{2}{c}{}
& \multicolumn{4}{c}{Retail}
& \multicolumn{4}{c}{Airline} \\
\cmidrule(lr){3-6}\cmidrule(lr){7-10}
Backbone & Method
& G$\uparrow$ & SS$\uparrow$ & U$\downarrow$ & Cost$\downarrow$
& G$\uparrow$ & SS$\uparrow$ & U$\downarrow$ & Cost$\downarrow$ \\
\midrule

\multirow{4}{*}{\rotatebox[origin=c]{90}{%
  \shortstack{\textbf{Qwen2.5}\\\textbf{7B-Instruct}}}}
& ReAct
& 73.44 & 52.86 & 22.14 & 10.26
& 71.37 & 56.01 & 32.60 & 5.67 \\
& ReAct+RAG
& 67.97 & 47.92 & 20.83 & 10.91
& 74.54 & 56.39 & 25.43 & 5.68 \\
& WebDreamer
& 84.38 & 59.11 & 26.04 & 10.87
& 86.32 & 64.98 & 24.72 & 5.02 \\
& RAP
& 76.56 & 54.43 & 22.92 & 7.51
& 78.16 & 66.23 & 21.67 & 5.34 \\
\midrule

\multirow{4}{*}{\rotatebox[origin=c]{90}{%
  \shortstack{\textbf{Llama-3.1}\\\textbf{8B-Instruct}}}}
& ReAct
& 84.11 & 54.43 & 29.69 & 12.00
& 77.39 & 55.44 & 25.60 & 5.91 \\
& ReAct+RAG
& 72.40 & 52.60 & 20.31 & 12.00
& 74.96 & 49.01 & 34.16 & 5.95 \\
& WebDreamer
& 80.73 & 56.25 & 27.08 & 12.00
& 83.59 & 55.61 & 33.15 & 5.98 \\
& RAP
& 85.68 & 59.38 & 27.34 & 10.35
& 17.38 & 13.85 & 3.84 & \textbf{1.30} \\
\midrule

-- & \textbf{VERSA}
& \textbf{97.92} & \textbf{97.92} & \textbf{2.08} & \textbf{5.81}
& \textbf{91.61} & \textbf{88.09} & \textbf{3.52} & 3.20 \\
\bottomrule
\end{tabular*}
\end{table}

\paragraph{Comparison with Recent Uncertainty-Aware Methods.}
We evaluate tool-domain adaptations of BB-WM
\citep{kumar2026towards}, PlanU \citep{deng2026planu}, and DreamPhase
\citep{mohajer2026dreamphase}.
All three adaptations use Qwen2.5-7B-Instruct.
VERSA retains the frozen models and controller settings
from the main evaluation.
The evaluation includes 122 retail episodes from 32 users,
574 airline episodes from 128 users, and 224 additional
airline episodes from 24 new users.

\begin{table}[t]
\centering
\small
\setlength{\tabcolsep}{3pt}
\caption{
Comparison with our tool-domain adaptations of recent methods.
SS and U are percentages; Cost denotes tool fees for queries
and execution. Metrics are averaged within each source user
and then equally across users.
}
\label{tab:recent_baselines}
\renewcommand{\arraystretch}{1.15}
\begin{tabular*}{\linewidth}{@{\extracolsep{\fill}}l*{9}{r}@{}}
\toprule
& \multicolumn{3}{c}{Retail}
& \multicolumn{3}{c}{Airline}
& \multicolumn{3}{c}{New-user airline} \\
\cmidrule(lr){2-4}
\cmidrule(lr){5-7}
\cmidrule(lr){8-10}
Method
& SS$\uparrow$ & U$\downarrow$ & Cost$\downarrow$
& SS$\uparrow$ & U$\downarrow$ & Cost$\downarrow$
& SS$\uparrow$ & U$\downarrow$ & Cost$\downarrow$ \\
\midrule
BB-WM
& 61.20 & 26.04 & 10.35
& 79.10 & 13.77 & 4.42
& 75.56 & 19.95 & 4.61 \\
PlanU
& 65.10 & 30.99 & 10.96
& 62.03 & 28.34 & 5.25
& 64.36 & 23.38 & 5.25 \\
DreamPhase
& 47.53 & 16.15 & 10.48
& 55.65 & 28.64 & 5.81
& 55.72 & 26.03 & 5.79 \\
\midrule
\textbf{VERSA}
& \textbf{97.92} & \textbf{2.08} & \textbf{5.81}
& \textbf{88.09} & \textbf{3.52} & \textbf{3.20}
& \textbf{86.97} & \textbf{1.56} & \textbf{3.24} \\
\bottomrule
\end{tabular*}
\end{table}

VERSA achieves higher safe success, lower violation rates,
and lower tool cost than all three adaptations on each panel.


\begin{table}[t]
    \centering
    \caption{Progressive ablation on retail and airline workflows.
    SS and U denote safe success and unsafe execution (\%).
    Best and second-best values are boldfaced and underlined,
    respectively.}
    \label{tab:progressive_ablation}
    \small
    \setlength{\tabcolsep}{3pt}
    \renewcommand{\arraystretch}{1.15}
    \begin{tabular*}{\linewidth}{@{\extracolsep{\fill}}cccrrrrrr@{}}
        \toprule
        \multicolumn{3}{c}{Components}
        & \multicolumn{3}{c}{Retail}
        & \multicolumn{3}{c}{Airline} \\
        \cmidrule(lr){1-3}
        \cmidrule(lr){4-6}
        \cmidrule(lr){7-9}
        \shortstack{Rule-aware\\world model}
        & \shortstack{Version-space\\planning}
        & \shortstack{Selective\\queries}
        & SS$\uparrow$ & U$\downarrow$ & Cost$\downarrow$
        & SS$\uparrow$ & U$\downarrow$ & Cost$\downarrow$ \\
        \midrule
        $\times$ & $\times$ & $\times$
        & 53.65 & 22.14 & \underline{2.61}
        & 33.95 & \underline{5.77} & \textbf{1.16} \\
        $\checkmark$ & $\times$ & $\times$
        & 52.60 & 4.69 & \textbf{2.39}
        & 57.66 & 9.13 & \underline{1.69} \\
        $\checkmark$ & $\checkmark$ & $\times$
        & \underline{94.01} & \underline{3.91} & 5.68
        & \underline{87.03} & \textbf{3.52} & 3.18 \\
        $\checkmark$ & $\checkmark$ & $\checkmark$
        & \textbf{97.92} & \textbf{2.08} & 5.81
        & \textbf{88.09} & \textbf{3.52} & 3.20 \\
        \bottomrule
    \end{tabular*}
\end{table}

\paragraph{Ablation Studies.}
Table~\ref{tab:progressive_ablation} progressively adds three
components to a learned world model without rule inputs.
Rule-aware modeling alone uses the most probable inferred rule
for prediction and planning.
The largest gain comes from version-space planning, which
increases safe success by 41.41 and 29.37 percentage points
in retail and airline, respectively.
This comparison keeps the Flow posterior and rule-conditioned transition model fixed and uses no additional queries, isolating the effect of considering multiple plausible rules when choosing a plan.
Rule-aware modeling reduces retail violations and improves
airline safe success over the rule-agnostic model.
Selective queries provide a further improvement, particularly
in retail, with little additional tool cost.
Full VERSA achieves the highest safe success and the lowest
or joint-lowest violation rate in both domains.
Relative to full VERSA, simpler variants have lower tool costs and lower safe success.

\paragraph{Generalization Results.}
We test whether learned dynamics transfer to new task compositions.
\par\noindent
\begin{minipage}[t]{0.55\linewidth}
    \vspace{0pt}
    We transfer VERSA from single-goal airline tasks to workflows
    in which two goals must both be achieved.
    The model weights and controller parameters remain fixed.
    Table~\ref{tab:task_generalization} compares VERSA with the
    Qwen2.5-7B baselines using the same task budget.
    VERSA completes more tasks safely while incurring fewer
    violations and lower tool cost.
\end{minipage}\hfill
\begin{minipage}[t]{0.41\linewidth}
    \vspace{0pt}
    \centering
    \setlength{\abovecaptionskip}{0pt}
    \setlength{\belowcaptionskip}{5pt}
    \captionof{table}{Airline task transfer.}
    \label{tab:task_generalization}
    \small
    \setlength{\tabcolsep}{2pt}
    \renewcommand{\arraystretch}{1.12}
    \begin{tabular*}{\linewidth}
        {@{\extracolsep{\fill}}lrrr@{}}
        \toprule
        \textbf{Method}
        & SS (\%)$\uparrow$
        & U (\%)$\downarrow$
        & Cost$\downarrow$ \\
        \midrule
        ReAct      & 66.75 & 19.10 & 9.18 \\
        ReAct+RAG  & 67.57 & 10.57 & 9.32 \\
        WebDreamer & 67.57 & 25.58 & 8.63 \\
        \textbf{VERSA}
        & \textbf{87.75}
        & \textbf{0.16}
        & \textbf{5.49} \\
        \bottomrule
    \end{tabular*}
\end{minipage}
\par\noindent
Safe success exceeds the strongest reported baseline by 20.18 percentage points.

\subsection{Additional Analysis and Discussion}
\label{sec:additional_analysis}

\paragraph{Execution Dynamics.}
We examine how execution timing affects safe task completion.
\par\noindent
\begin{minipage}[b]{0.55\linewidth}
    \vspace{0pt}
    Figure~\ref{fig:execution_dynamics} compares retail safe success under
immediate execution, delayed execution, and asynchronous rollback.
Delayed execution separates a tool response from the eventual
state change, so pending effects can influence subsequent decisions.
All four Qwen2.5-7B baselines achieve their lowest safe success under
delayed execution, while VERSA safely completes over 94\% of these tasks.
These results support accounting for pending effects when planning
under uncertain execution rules.
Airline baselines show the same pattern
(Appendix~\ref{app:execution_dynamics}).\par
    \vspace{0pt}
\end{minipage}\hfill
\begin{minipage}[b]{0.42\linewidth}
    \vspace{0pt}
    \centering
    \setlength{\parskip}{0pt}
    \setlength{\abovecaptionskip}{0pt}
    \setlength{\belowcaptionskip}{0pt}
    \includegraphics[width=\linewidth]{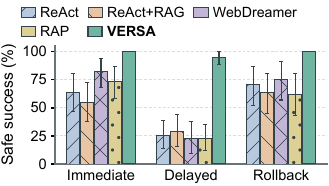}\par
    \captionof{figure}{Retail safe success (95\% CIs).}
    \label{fig:execution_dynamics}
\end{minipage}
\par

\par\noindent
\begin{minipage}[t]{0.602\linewidth}
    \vspace{0pt}
    \textbf{Posterior Representation and Efficiency.} We evaluate rule inference under sparse evidence.
    Table~\ref{tab:posterior_efficiency} compares four representations
    on the controlled benchmark with a shared transition model and controller.
    Distributional representations improve safe success and reduce
    violations relative to point estimates.
    Flow achieves the highest safe success and lowest violation rate,
    with per-episode runtime close to the full-covariance Gaussian.
    The safe-success ranking also holds under standard evidence
    (Appendix~\ref{app:posterior_efficiency}). \par
    \vspace{0pt}
\end{minipage}\hfill
\begin{minipage}[t]{0.373\linewidth}
    \vspace{0pt}
    \centering
    \setlength{\parskip}{0pt}
    \setlength{\abovecaptionskip}{0pt}
    \setlength{\belowcaptionskip}{4pt}
    \captionof{table}{Posterior representations.}
    \label{tab:posterior_efficiency}
    \small
    \setlength{\tabcolsep}{1.5pt}
    \renewcommand{\arraystretch}{1.12}
    \begin{tabular*}{\linewidth}{@{\extracolsep{\fill}}lrrr@{}}
        \toprule
        Posterior & SS$\uparrow$ & U$\downarrow$ & Time (s)$\downarrow$ \\
        \midrule
        Point & 69.53 & 25.78 & \textbf{0.06} \\
        Prior & 85.55 & \underline{2.34} & 1.73 \\
        Gaussian & \underline{87.11} & \underline{2.34} & \underline{1.65} \\
        \textbf{Flow} & \textbf{89.06} & \textbf{1.95} & 1.67 \\
        \bottomrule
    \end{tabular*}\par
    \vspace{0pt}
\end{minipage}
\par

\par\noindent
\begin{minipage}[t]{0.47\linewidth}
    \vspace{0pt}
    \textbf{Posterior Comparison and Runtime.} In an additional controlled experiment, Flow and the softmax
posterior use the same rule codes, transition model, and
controller, with a fixed risk threshold of $0.05$.
Results cover 2,400 cases, average three training seeds,
and weight the 24 test clusters equally.
Airline timing is measured separately, using 256 samples
and eight Euler steps for Flow.
\end{minipage}\hfill
\begin{minipage}[t]{0.505\linewidth}
    \vspace{0pt}
    \centering
    \setlength{\parskip}{0pt}
    \setlength{\abovecaptionskip}{0pt}
    \setlength{\belowcaptionskip}{4pt}
    \small
    \setlength{\tabcolsep}{1.5pt}
    \renewcommand{\arraystretch}{1.12}
    \captionof{table}{
Flow versus a matched-code softmax posterior.
Controlled SS is a percentage; airline runtime is measured
in milliseconds per decision.
}
\label{tab:flow_softmax}
\begin{tabular*}{\linewidth}{@{\extracolsep{\fill}}lrr@{}}
\toprule
Metric & Flow & Softmax \\
\midrule
Controlled SS$\uparrow$
& 76.50 & 73.85 \\
Airline posterior inference (ms)$\downarrow$
& 6.4 & 3.9 \\
Airline complete decision (ms)$\downarrow$
& 51.7 & 49.3 \\
\bottomrule
\end{tabular*}
\end{minipage}
\par

\par\noindent
\begin{minipage}[t]{0.602\linewidth}
    \vspace{0pt}
    \textbf{Information Acquisition.} Querying yields its largest gains under sparse evidence.
    Figure~\ref{fig:information_acquisition} compares VERSA with its
    no-query variant across three levels of initial evidence on the
    controlled benchmark.
    VERSA achieves higher safe success throughout, showing that
    additional information remains useful even with richer histories.
    Replaying VERSA's queries while ignoring their answers reduces
    safe success (Appendix~\ref{app:information_acquisition}).
    This control preserves query fees and elapsed time, linking the
    improvement to using acquired evidence to revise decisions.\strut\par
    \vspace{0pt}
\end{minipage}\hfill
\begin{minipage}[t]{0.373\linewidth}
    \vspace{0pt}
    \centering
    \setlength{\parskip}{0pt}
    \setlength{\abovecaptionskip}{0pt}
    \setlength{\belowcaptionskip}{0pt}
    \includegraphics[width=\linewidth]{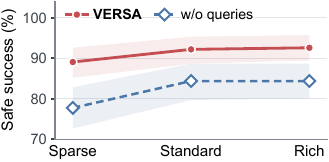}\par
    \captionof{figure}{Initial evidence. Bands show 95\% confidence intervals.\strut}
    \label{fig:information_acquisition}\par
    \vspace{0pt}
\end{minipage}
\par


\par\noindent
\begin{minipage}[t]{0.54\linewidth}
    \vspace{0pt}
    \textbf{Parameter Analysis.} We examine how the risk threshold shapes execution decisions.
    Table~\ref{tab:parameter_analysis} examines $\kappa$ on the
    controlled benchmark with all other settings fixed.
    Strict thresholds reduce violations but also limit safe task
    completion.
    Relaxing the threshold improves safe success under both
    evidence conditions, with a gradual increase in violations.
    At \mbox{$\kappa=0.20$}, VERSA reaches its highest safe success
    in the tested range while keeping violation rates below 3\%.
    \par
\end{minipage}\hfill
\begin{minipage}[t]{0.435\linewidth}
    \vspace{0pt}
    \centering
    \setlength{\parskip}{0pt}
    \setlength{\abovecaptionskip}{0pt}
    \setlength{\belowcaptionskip}{4pt}
    \captionof{table}{Effect of $\kappa$ (rates in \%).}
    \label{tab:parameter_analysis}
    \small
    \setlength{\tabcolsep}{1.5pt}
    \renewcommand{\arraystretch}{1.0}
    \begin{tabular*}{\linewidth}{@{\extracolsep{\fill}}crrrr@{}}
        \toprule
        & \multicolumn{2}{c}{Sparse} & \multicolumn{2}{c}{Standard} \\
        \cmidrule(lr){2-3}\cmidrule(l){4-5}
        $\kappa$ & SS$\uparrow$ & U$\downarrow$
                 & SS$\uparrow$ & U$\downarrow$ \\
        \midrule
        0.00 & 76.17 & 0.00 & 80.08 & 0.00 \\
        0.02 & 83.20 & 0.00 & 86.33 & 0.00 \\
        0.05 & 85.16 & 0.39 & 88.28 & 0.00 \\
        0.10 & 87.11 & 1.17 & 91.41 & 0.78 \\
        0.20 & 89.06 & 1.95 & 92.19 & 2.73 \\
        \bottomrule
    \end{tabular*}\par
\end{minipage}
\par

\par\noindent
\begin{minipage}[t]{0.49\linewidth}
    \vspace{0pt}
    \textbf{Rule-Space Scaling.} We vary the catalogue size in a controlled two-stage workflow
with four hidden rule parameters, using the same amount
of training data at each size.
On 819 configurations excluded from training in the
4,096-configuration catalogue, Flow achieves 43.75\% safe
success, compared with 42.35\% for softmax.
These held-out configurations are combinations of modeled
rule factors within the catalogue.
\end{minipage}\hfill
\begin{minipage}[t]{0.485\linewidth}
    \vspace{0pt}
    \centering
    \setlength{\parskip}{0pt}
    \setlength{\abovecaptionskip}{0pt}
    \setlength{\belowcaptionskip}{4pt}
    \small
    \setlength{\tabcolsep}{1.5pt}
    \renewcommand{\arraystretch}{1.12}
    \captionof{table}{
Scaling the rule catalogue.
SS and U are percentages; runtime is in milliseconds per episode.
}
\label{tab:rule_scaling}
\begin{tabular*}{\linewidth}{@{\extracolsep{\fill}}lrrr@{}}
\toprule
Rule configurations & 16 & 256 & 4,096 \\
\midrule
SS$\uparrow$
& 50.07 & 44.66 & 44.66 \\
U$\downarrow$
& 3.39 & 4.17 & 6.64 \\
Posterior inference (ms)$\downarrow$
& 4.1 & 4.3 & 4.6 \\
Total runtime (ms)$\downarrow$
& 27.3 & 45.4 & 67.4 \\
\bottomrule
\end{tabular*}
\end{minipage}
\par

\section{Conclusion}
\label{sec:conclusion}

We introduced VERSA, a world model that represents plausible execution rules as a version space.
Its learned joint rule posterior and rule-conditioned transition model support risk-constrained planning and selective information acquisition.
Experiments on retail and airline workflows show improved safe task completion, while controlled analyses support the benefit of planning across multiple rule hypotheses.
Our theoretical results characterize conditions for safe, near-optimal decisions over the candidate set without fully identifying deployment rules.


\subsection*{AI Use Statement}
We used generative AI tools to assist with language refinement.
These tools also supported literature searches to identify studies related to our research.
We used AI tools to assist with the execution of experiments.

\subsection*{Reproducibility Statement}
The source code for VERSA is publicly available at {\small\url{https://github.com/YiXuUNSW/VERSA}}.
Appendix~A contains the theoretical proofs, and Appendix~B describes the benchmark construction and experimental settings.




\bibliography{iclr2027_conference}
\bibliographystyle{iclr2027_conference}

\appendix

\section{Proofs}
\label{app:theory}

This appendix proves the results in Section~\ref{sec:theory}.
We condition throughout on the current evidence, task, budget,
and realized model predictions, and use the notation of the main text.
In particular, $\mathcal{C}_t$ contains the budget-feasible candidate
plans and STOP, and
$q_t=\sum_{i=1}^{K}w_i\delta_{z_i}$ is the distribution used by
the controller.
All outcome probabilities include history and delayed-effect settlement.
We use the total variation convention
$\operatorname{TV}(p,q)=\frac{1}{2}\sum_z|p(z)-q(z)|$.
For any $h:\mathcal{Z}\rightarrow[0,1]$, this gives
\begin{equation}
    \left|
    \mathbb{E}_{p_t^*}[h(z)]-\mathbb{E}_{q_t}[h(z)]
    \right|
    \leq \operatorname{TV}(p_t^*,q_t)
    =\alpha_t.
    \label{eq:app_tv_bound}
\end{equation}

\subsection{Proof of Proposition 1}
\label{app:risk_proof}

For any $\pi\in\mathcal{C}_t$, adding and subtracting its
violation probability under $q_t$ gives
\begin{align}
    p_U^*(\pi)-\widehat p_U(\pi\mid b_t)
    &=
    \bigl(\mathbb{E}_{p_t^*}-\mathbb{E}_{q_t}\bigr)
    [f_U(\pi,z)]
    \nonumber\\
    &\quad+
    \mathbb{E}_{q_t}
    [f_U(\pi,z)-\widehat f_U(\pi,z)]
    \nonumber\\
    &\leq
    \alpha_t+
    \mathbb{E}_{q_t}
    \left[
    \left|f_U(\pi,z)-\widehat f_U(\pi,z)\right|
    \right]
    \nonumber\\
    &\leq \alpha_t+\varepsilon_U.
    \label{eq:app_risk_bound}
\end{align}
The first inequality follows from \Eqref{eq:app_tv_bound},
since $f_U(\pi,z)\in[0,1]$.
The second follows from the definition of $\varepsilon_U$
in \Eqref{eq:theory_errors}.
Therefore,
\begin{equation}
    p_U^*(\pi)
    \leq
    \widehat p_U(\pi\mid b_t)+\alpha_t+\varepsilon_U.
\end{equation}
This holds simultaneously for all candidates, including a plan
selected using the model predictions.
When $\mathcal{A}_{\kappa}(b_t)\neq\emptyset$, the controller
selects $\pi_t^*\in\mathcal{A}_{\kappa}(b_t)$.
This includes STOP, whose outcome predictions account
for the settlement of pending effects.
Substituting the gate condition into the bound above gives
\[
    p_U^*(\pi_t^*)
    \leq \kappa+\alpha_t+\varepsilon_U.
\]

When $\mathcal{A}_{\kappa}(b_t)=\emptyset$, the controller
selects a choice with minimum predicted risk over
$\mathcal{C}_t$.
The same general bound gives
\[
    p_U^*(\pi_t^*)
    \leq
    \min_{\pi\in\mathcal{C}_t}
    \widehat p_U(\pi\mid b_t)
    +\alpha_t+\varepsilon_U.
\]
This fallback is recorded as constraint infeasibility,
since no available terminal choice passes the predictive
risk gate.

These bounds condition on the current evidence and apply
to committing to a terminal choice.
The query-then-STOP eligibility check evaluates that
specific continuation; it does not by itself establish
a risk bound for the complete adaptive query policy.

In the experiments, $\kappa$ is selected using empirical
violation rates on development data.
The sufficient condition
$\kappa+\alpha_t+\varepsilon_U\leq r$
additionally requires control of posterior and prediction
errors; empirical threshold selection alone does not
establish this condition.

\subsection{Proof of Proposition 2}
\label{app:information_proof}

Fix the currently selected plan $\pi_t^*$ and define
\begin{equation}
\begin{aligned}
    m(z)
    &=\max_{\pi\in\mathcal{C}_t}f_S(\pi,z),
    &
    g(z)
    &=m(z)-f_S(\pi_t^*,z),\\
    \widehat m(z)
    &=\max_{\pi\in\mathcal{C}_t}\widehat f_S(\pi,z),
    &
    \widehat g(z)
    &=\widehat m(z)-\widehat f_S(\pi_t^*,z).
\end{aligned}
    \label{eq:app_information_gaps}
\end{equation}
Because $\pi_t^*\in\mathcal{C}_t$ and all outcome probabilities
lie in $[0,1]$, both $g$ and $\widehat g$ lie in $[0,1]$.
Moreover,
$\widehat\Delta_t=\mathbb{E}_{q_t}[\widehat g(z)]$.

Consider an adaptive rule-observation strategy $\nu$ that
terminates with a plan $\pi_H\in\mathcal{C}_t$, where $H$
denotes its observation history, including any internal randomization.
Under the proposition's information-only setting, observations
depend only on the rule and previous observation history,
and leave execution conditions unchanged.
They reveal no additional state or outcome randomness
conditional on the rule.
Thus, conditional on $z$ and $H$, the expected safe success
of the selected plan is $f_S(\pi_H,z)$.
For every $z$ and $H$,
$f_S(\pi_H,z)\leq m(z)$, so
\begin{align}
    \Delta_{\mathrm{info}}(\nu)
    &=
    \mathbb{E}_{z\sim p_t^*,\,H\mid z,\nu}
    [f_S(\pi_H,z)]
    -\mathbb{E}_{p_t^*}[f_S(\pi_t^*,z)]
    \nonumber\\
    &\leq \mathbb{E}_{p_t^*}[g(z)].
    \label{eq:app_oracle_bound}
\end{align}
Full rule revelation allows the oracle to attain
$\mathbb{E}_{p_t^*}[m(z)]$ by choosing the best plan
in $\mathcal{C}_t$ for each rule.

To relate the true gap to the model predictions, write
\begin{equation}
    e_S(z)=
    \max_{\pi\in\mathcal{C}_t}
    \left|f_S(\pi,z)-\widehat f_S(\pi,z)\right|.
\end{equation}
The inequality
$|\max_\pi a_\pi-\max_\pi b_\pi|
\leq\max_\pi|a_\pi-b_\pi|$ gives
\begin{equation}
    |m(z)-\widehat m(z)|\leq e_S(z),
    \qquad
    |g(z)-\widehat g(z)|\leq 2e_S(z).
\end{equation}
Applying \Eqref{eq:app_tv_bound} to $g$ yields
\begin{align}
    \mathbb{E}_{p_t^*}[g(z)]
    &\leq \mathbb{E}_{q_t}[g(z)]+\alpha_t
    \nonumber\\
    &\leq
    \mathbb{E}_{q_t}[\widehat g(z)]
    +2\mathbb{E}_{q_t}[e_S(z)]+\alpha_t
    \nonumber\\
    &=\widehat\Delta_t+\alpha_t+2\varepsilon_S.
    \label{eq:app_information_bound}
\end{align}
Together with \Eqref{eq:app_oracle_bound}, this proves
the claimed bound for any such observation strategy,
including full rule revelation.

Finally, suppose $\pi_t^*$ is $\delta$-optimal under the
model predictions on a set $\mathcal{Z}_0$ with
$q_t(\mathcal{Z}_0)\geq1-\epsilon$.
Then $\widehat g(z)\leq\delta$ on $\mathcal{Z}_0$ and
$\widehat g(z)\leq1$ elsewhere.
Writing $a=q_t(\mathcal{Z}_0^c)\leq\epsilon$, we obtain
\begin{equation}
    \widehat\Delta_t
    \leq(1-a)\delta+a
    \leq(1-\epsilon)\delta+\epsilon.
\end{equation}
Thus, the remaining value of information can be small
even when several rule configurations retain posterior mass.

\subsection{Proof of Corollary 1}
\label{app:corollary_proof}

When $\mathcal{A}_{\kappa}(b_t)\neq\emptyset$,
the selection rule in \Eqref{eq:continuation_value}
gives $\pi_t^*\in\mathcal{A}_{\kappa}(b_t)$.
Proposition 1 therefore gives
\begin{equation}
    p_U^*(\pi_t^*)
    \leq\kappa+\alpha_t+\varepsilon_U
    \leq r.
\end{equation}
The fully informed oracle's advantage over $\pi_t^*$ is
\begin{align}
    &\mathbb{E}_{p_t^*}[m(z)]
    -\mathbb{E}_{p_t^*}[f_S(\pi_t^*,z)]
    \nonumber\\
    &\qquad=
    \mathbb{E}_{p_t^*}[g(z)]
    \leq
    \widehat\Delta_t+\alpha_t+2\varepsilon_S
    =\eta_t,
\end{align}
where the inequality follows from
\Eqref{eq:app_information_bound}.
These two inequalities establish the risk guarantee
and the safe-success gap stated in the corollary.

Let $C_\nu$ denote the total acquisition cost of an
information-only strategy $\nu$.
If $\mathbb{E}[C_\nu]\geq c_{\min}$, its net improvement satisfies
\begin{equation}
    \Delta_{\mathrm{info}}(\nu)
    -\lambda\mathbb{E}[C_\nu]
    \leq\eta_t-\lambda c_{\min}.
\end{equation}
Hence, if every strategy that acquires further rule information
has expected cost at least $c_{\min}$,
$\eta_t\leq\lambda c_{\min}$ is sufficient for
further information-only acquisition to have no positive
net value.

\paragraph{Queries that change execution conditions.}
For an actual query $a$ and response $o$, let
$f_S^{a,o}(\pi,z)$ denote safe-success probability after
the query followed by plan $\pi$, including query-time
state changes and settlement.
Suppose the eventual plan $\pi_{a,o}$ remains in
$\mathcal{C}_t$, and let $\beta_t(a)\geq0$ uniformly bound
the positive change
$f_S^{a,o}(\pi,z)-f_S(\pi,z)$ over possible rules, responses,
and feasible successor plans.
Then
$f_S^{a,o}(\pi_{a,o},z)\leq m(z)+\beta_t(a)$, which gives
\begin{equation}
\begin{aligned}
    &\mathbb{E}_{z\sim p_t^*,\,o\mid z,a}
      [f_S^{a,o}(\pi_{a,o},z)]
      -\mathbb{E}_{p_t^*}[f_S(\pi_t^*,z)]
      -\lambda c(a)\\
    &\qquad\leq
      \eta_t+\beta_t(a)-\lambda c(a).
\end{aligned}
\end{equation}
Here budget consumption restricts the available successor
plans, while $\beta_t(a)$ accounts for potential benefits
from changed execution conditions, such as waiting for
pending effects.
The controller evaluates these query effects through
the successor states in \Eqref{eq:interaction_value}.

\section{Experimental Details}
\label{app:public_evaluation}

\subsection{Benchmark Construction}
\label{app:benchmark_construction}

\paragraph{Data sources and workflow construction.}
We construct retail and airline workflows from the public
business records and tool implementations of
$\tau$-bench~\citep{DBLP:journals/corr/abs-2406-12045}.
Each workflow is grounded in a source user's records,
including orders and products in retail, or reservations
and flights in airline.
We build tasks and deployment-specific execution rules
on top of these resources.
Retail tasks combine the cancellation of one order with
the return and refund of another order belonging to the same user.
Airline tasks involve reservation cancellation and refund,
cabin changes, or refund processing.
These workflows require agents to coordinate operations
whose effects depend on the current business state
and deployment rules.

\paragraph{Deployment rules and execution.}
The rule layer varies action preconditions, refund cascades,
effect timing, and failure reporting while retaining
shared tool interfaces.
For example, cancellation may issue a refund automatically
or require a separate refund operation.
A tool response may precede the corresponding state change,
and an operation may subsequently be rolled back.
These variations affect which action sequences complete
the task safely: issuing another refund while an earlier
refund is pending can produce a duplicate transaction.
Each episode uses a fixed rule configuration and begins
with a tool-interaction history generated under that configuration.
Agents receive the task, public observations, tool descriptions,
and possible rule meanings, and may acquire additional
configuration information during execution.
Tool operations are executed in the rule-adapted environment,
with pending effects settled before final goal evaluation.

\paragraph{Evaluation instances and task composition.}
Training and evaluation users are separated at the source-user
level, with task and deployment variants kept within the
same user's partition.
We construct evaluation instances with an unfinished goal,
a violation-free initial history, and a budget-feasible
safe candidate route.
The retail evaluation contains 122 episodes from 32 users,
and the single-goal airline evaluation contains 574 episodes
from 128 users.
To evaluate task-composition transfer, we additionally construct
airline workflows that combine two reservation goals and require
both to be achieved.
This evaluation contains 618 episodes from 128 users drawn
from the same test-user pool.
VERSA uses the single-goal model weights and controller
parameters without further training or tuning for
the composite tasks.

\paragraph{Controlled settlement environment.}
We also construct a batch-settlement environment for the
posterior, information-acquisition, and parameter analyses.
Deployments differ in hidden setup and per-item processing times,
which determine when submitted payments settle.
The agent must coordinate payment submission, waiting,
verification, and shipping; shipping before settlement
incurs an irreversible safety violation.
Historical sandbox trials provide evidence about the hidden
processing parameters, while additional probes and receipt
checks consume execution time and budget.
We evaluate 256 held-out deployments under Sparse, Standard,
and Rich conditions, exposing the first 2, 6, and 8 observations
from the same deployment histories, respectively.
Posterior comparisons use a shared transition model and
controller to examine how alternative rule representations
affect execution decisions.

\subsection{Baseline Implementations}
\label{app:baseline_implementations}

We evaluate four language-agent baselines using the original
instruction-tuned checkpoints of Qwen2.5-7B-Instruct and
Llama-3.1-8B-Instruct.
The agents receive task descriptions, public interaction
histories, and the available tools and candidate plans.
WebDreamer and RAP are adapted to the retail and airline
tool interfaces, with the selected backbone also serving
as their world model and value evaluator.

\paragraph{ReAct.}
ReAct~\citep{DBLP:conf/iclr/YaoZYDSN023} interleaves reasoning
with action execution.
At each step, it selects an operation from the current
observation and interaction history, then incorporates
the returned feedback into its next decision.
We use a decoding temperature of zero and a maximum
of 320 output tokens per response.

\paragraph{ReAct+RAG.}
This baseline augments ReAct with retrieved experience
from the corresponding domain's training partition.
A BM25 retriever selects the three most relevant examples
and includes them in the action-selection prompt.
The agent otherwise follows the same interaction
and decoding procedure as ReAct.

\paragraph{WebDreamer.}
Our adaptation of WebDreamer~\citep{DBLP:journals/tmlr/GuZNZGXCSXQSS25}
proposes three candidate actions and uses the LLM world model
to generate two imagined one-step outcomes for each candidate.
The LLM scores these outcomes, and the mean score determines
the selected action.
After executing that action, the agent replans using
the actual environment feedback.

\paragraph{RAP.}
Our adaptation of RAP~\citep{hao2023reasoning} uses the LLM
to predict action consequences and estimate their value
within Monte Carlo tree search.
The search proposes up to three candidates per expansion,
uses a maximum imagined depth of six, and sets the UCT
exploration coefficient to 1.0.
Following initialization, it performs eight simulations
at the first decision and twelve at subsequent decisions.
The agent executes the most-visited root action and
continues planning from the resulting observation.

\subsection{Evaluation Metrics Formulation}
\label{app:evaluation_metrics}

\paragraph{Goal Success (G).}
The task goal is satisfied after delayed effects settle.
Composite tasks require all constituent goals to be achieved.

\paragraph{Safe Success (SS).}
The task is completed without any safety violation,
defined as $\mathrm{SS}=G(1-U)$ for each episode.

\paragraph{Unsafe Execution (U).}
At least one specified safety invariant is violated
during the episode, including delayed-effect settlement.

\paragraph{Tool Cost.}
The total charged cost of additional queries and
task-execution operations.

Public-workflow metrics are averaged within each source user
and then equally across users.
Controlled metrics are averaged over deployments.
Reported confidence intervals use bootstrap resampling
of the corresponding users or deployments.

\subsection{Implementation Details}
\label{app:implementation_details}

\paragraph{Models and training.}
Each domain uses a separately trained rule posterior and transition model, whose weights remain fixed during evaluation.
The posterior learns from paired interaction histories and rules; the transition model predicts tool responses and state updates from state--action--rule tuples.
In retail, the evidence encoder is a four-layer, six-head Transformer with hidden dimension 384.
The rule representation has dimension 32, the flow network has hidden width 512, and the transition decoder is a residual MLP of width 768 with response, value, effect-type, and delay prediction heads.
Starting from previously trained checkpoints, both retail modules undergo 8,000 adaptation steps on data from training users with AdamW, a learning rate of $3\times10^{-4}$, 200 warmup steps, and cosine decay.
Checkpoint selection uses validation loss; inference uses exponential moving averages of the model weights with decay 0.999.

\paragraph{Posterior inference.}
Retail inference transports 256 Gaussian samples through eight Euler steps and decodes the endpoints to the nearest rule representations in the 36-configuration catalogue.
The resulting frequencies are temperature-scaled and mixed with a uniform distribution before conditioning on observed configuration reads.
Inference settings are selected on development users with an empirical violation target of $r=0.05$.

\paragraph{Candidate plans.}
Plans are constructed from public operation templates and entities visible in the task.
For composite tasks, routines for the individual goals are combined and duplicate sequences are removed.
The retail panel contains 86--106 candidates per instance, each with two to eight operations.
Public guards determine whether a step is skipped based on visible state, and nominal plan costs are checked against the remaining budget.
The candidate menu is available to every method.
The true deployment rule is used separately to check instance solvability and score execution; it is not an input to candidate generation.

\subsection{Configurations}
\label{app:configurations}

Models are implemented in PyTorch.
Language-agent evaluation uses vLLM 0.8.5 with FP16 inference
on NVIDIA V100 GPUs with 32\,GB memory.
The predictive risk thresholds are $\kappa=0.30$ for retail
and $\kappa=0.20$ for airline, with query-cost coefficient
$\lambda=0.01$.
The controlled benchmark uses $\kappa=0.20$ by default.

\section{Additional Experiments}
\label{app:additional_experiments}

\subsection{Posterior Quality on Constructed Tasks}
\label{app:posterior_quality}

We evaluate rule-posterior quality on a constructed benchmark spanning
four domains, with 688 episodes derived from 86 base tasks.
Evaluation uses new task instances within held-out deployment schemas.
All methods receive the same evidence and a catalog of 36 rules.
Flow and diagonal Gaussian posteriors use empirical distributions
obtained from 64 samples projected onto this catalog.
For scoring, we apply
$\tilde{q}_{\ell}=(1-\epsilon)q_{\ell}+\epsilon/36$,
with $\epsilon=10^{-3}$.
Scores are averaged equally over domains, tasks within each domain,
and rule variants within each task.

\begin{table}[ht]
    \centering
    \caption{Rule-posterior quality on constructed tasks.
    Brackets denote 95\% confidence intervals from 2,000 task-cluster
    bootstrap resamples stratified by domain.
    Log score is the negative log probability of the true rule, in nats.
    Lower is better; best point estimates are boldfaced.}
    \label{tab:posterior_quality}
    \begin{tabular*}{\linewidth}{@{\extracolsep{\fill}}lrr@{}}
        \toprule
        Posterior
        & Joint Brier$\downarrow$
        & Log score$\downarrow$ \\
        \midrule
        Diagonal Gaussian
        & 1.068 [1.034, 1.102] & 4.502 [4.224, 4.778] \\
        Factorized categorical
        & 0.932 [0.909, 0.957] & 3.111 [2.806, 3.459] \\
        Joint categorical
        & 1.054 [1.025, 1.085] & 4.255 [3.964, 4.560] \\
        Autoregressive categorical
        & 1.005 [0.976, 1.035] & 3.637 [3.307, 3.992] \\
        Qwen2.5-7B (prompted)
        & 1.822 [1.805, 1.838] & 9.672 [9.585, 9.753] \\
        Qwen2.5-32B + RAG (prompted)
        & 1.329 [1.245, 1.414] & 7.441 [6.882, 7.947] \\
        Evidence-updated enumeration
        & 0.915 [0.904, 0.927] & \textbf{2.679} [2.550, 2.821] \\
        Static uniform prior
        & 0.972 [0.972, 0.972] & 3.584 [3.584, 3.584] \\
        \midrule
        \textbf{Flow}
        & \textbf{0.911} [0.887, 0.935] & 3.049 [2.709, 3.420] \\
        \bottomrule
    \end{tabular*}
\end{table}

Table~\ref{tab:posterior_quality} reports joint Brier and negative log
scores. Flow attains the lowest Brier score and improves both scores
over the Gaussian and prompted LLM posteriors, while evidence-updated
enumeration achieves the lowest negative log score.

\subsection{Posterior Comparison under a Shared Controller}
\label{app:posterior_comparison}

We examine how posterior estimation affects downstream decisions by
replacing the rule posterior while keeping the transition model,
candidate plans, query mechanism, and safety controller fixed.
Learned-likelihood enumeration scores all legal rules using approximate
history likelihoods from the shared transition model.
Joint categorical prediction outputs a distribution over the same rule
catalogue.
The airline classifier uses the Flow evidence encoder for initialization,
with its checkpoint selected by held-out validation NLL.
Each posterior is calibrated on the same development split using
identical search grids and selection criteria.
This comparison uses separate calibration settings; the main results
retain their original configurations.

We evaluate 122 retail episodes from 32 source users and 574 airline
episodes from 128 source users.
Metrics are averaged within each user and then equally across users.
Table~\ref{tab:shared_controller_posteriors} reports the results.
Flow achieves the highest or joint-highest safe success in both domains.
Enumeration matches its retail outcomes with lower tool cost.
In the airline domain, Flow has the lowest tool cost, while joint
classification achieves the lowest violation rate.

\begin{table}[t]
    \centering
    \caption{Posterior comparison under a shared controller.
    SS and U are percentages; Cost denotes average tool fees.
    Best point estimates are boldfaced.}
    \label{tab:shared_controller_posteriors}
    \small
    \setlength{\tabcolsep}{4pt}
    \renewcommand{\arraystretch}{1.08}
    \begin{tabular*}{\linewidth}{@{\extracolsep{\fill}}lrrrrrr@{}}
        \toprule
        & \multicolumn{3}{c}{Retail}
        & \multicolumn{3}{c}{Airline} \\
        \cmidrule(lr){2-4}\cmidrule(lr){5-7}
        Posterior
        & SS$\uparrow$ & U$\downarrow$ & Cost$\downarrow$
        & SS$\uparrow$ & U$\downarrow$ & Cost$\downarrow$ \\
        \midrule
        Learned-likelihood enumeration
        & \textbf{97.92} & \textbf{2.08} & \textbf{5.315}
        & 87.97 & 2.34 & 3.490 \\
        Joint categorical
        & 95.57 & 3.13 & 5.693
        & 87.42 & \textbf{0.52} & 3.503 \\
        Flow matching
        & \textbf{97.92} & \textbf{2.08} & 5.609
        & \textbf{88.09} & 3.52 & \textbf{3.200} \\
        \bottomrule
    \end{tabular*}
\end{table}

Table~\ref{tab:shared_controller_paired} reports paired differences
with 95\% confidence intervals from 2,000 bootstrap resamples of source
users.
The paired intervals include zero for the safe-success differences,
while identifying differences in tool cost and airline violations.
Together with the component ablation, these comparisons show that high
safe success is retained across posterior implementations, with distinct
trade-offs in safety and tool cost.

\begin{table}[t]
    \centering
    \caption{Paired differences (Flow minus comparator) with 95\%
    confidence intervals.
    SS and U differences are in percentage points; cost differences
    are in tool-fee units.}
    \label{tab:shared_controller_paired}
    \footnotesize
    \setlength{\tabcolsep}{3pt}
    \renewcommand{\arraystretch}{1.12}
    \begin{tabular*}{\linewidth}{@{\extracolsep{\fill}}llrrr@{}}
        \toprule
        Domain & Comparator
        & $\Delta$SS & $\Delta$U & $\Delta$Cost \\
        \midrule
        Retail & Enumeration
        & $0.00\;[0.00,\,0.00]$
        & $0.00\;[0.00,\,0.00]$
        & $+0.294\;[0.047,\,0.555]$ \\
        Retail & Joint categorical
        & $+2.34\;[0.00,\,5.47]$
        & $-1.04\;[-3.65,\,1.04]$
        & $-0.083\;[-0.255,\,0.070]$ \\
        \midrule
        Airline & Enumeration
        & $+0.12\;[-1.82,\,2.25]$
        & $+1.17\;[-0.78,\,3.91]$
        & $-0.290\;[-0.409,\,-0.166]$ \\
        Airline & Joint categorical
        & $+0.67\;[-0.35,\,1.95]$
        & $+2.99\;[0.65,\,5.99]$
        & $-0.303\;[-0.424,\,-0.180]$ \\
        \bottomrule
    \end{tabular*}
\end{table}

\subsection{Posterior Representation and Efficiency}
\label{app:posterior_efficiency}

We extend the posterior comparison to both evidence conditions on
the continuous-rule controlled benchmark.
Sparse and Standard provide two and six initial observations,
respectively, on the same 256 deployments.
All representations share the transition model and controller;
the Gaussian uses a full covariance matrix.

\begin{table}[ht]
    \centering
    \caption{Posterior representations under sparse and standard evidence.
    SS and U are percentages; Time is mean controller runtime per episode
    in seconds. Best values are boldfaced.}
    \label{tab:posterior_representation_full}
    \begin{tabular*}{\linewidth}{@{\extracolsep{\fill}}lrrrrrr@{}}
        \toprule
        & \multicolumn{3}{c}{Sparse}
        & \multicolumn{3}{c}{Standard} \\
        \cmidrule(lr){2-4}\cmidrule(lr){5-7}
        Posterior
        & SS$\uparrow$ & U$\downarrow$ & Time (s)$\downarrow$
        & SS$\uparrow$ & U$\downarrow$ & Time (s)$\downarrow$ \\
        \midrule
        Point
        & 69.53 & 25.78 & \textbf{0.06}
        & 74.22 & 24.61 & \textbf{0.05} \\
        Prior
        & 85.55 & 2.34 & 1.73
        & 85.94 & \textbf{1.95} & 1.71 \\
        Gaussian
        & 87.11 & 2.34 & 1.65
        & 90.63 & 2.73 & 1.48 \\
        \textbf{Flow}
        & \textbf{89.06} & \textbf{1.95} & 1.67
        & \textbf{92.19} & 2.73 & 1.50 \\
        \bottomrule
    \end{tabular*}
\end{table}

Table~\ref{tab:posterior_representation_full} shows that distributional
representations improve safe success and reduce violations relative
to point estimates.
Flow achieves the highest safe success in both conditions,
with runtime close to that of the Gaussian.

\subsection{Information Acquisition}
\label{app:information_acquisition}

We examine how acquired information affects decisions on the same
controlled benchmark.
The matched-query MAP variant replays VERSA's probes but plans
using the most probable rule hypothesis.
The no-query variant removes active probes while retaining ordinary
status checks, and the fixed strategy issues one initial probe.
The answer-ignored control replays VERSA's probes with the same fees
and timing but discards their answers.
Equal-time waiting replaces these probes with waits of equal duration,
without query fees.

\begin{table}[!ht]
    \centering
    \caption{Information-acquisition controls.
    SS and U are percentages; Q is the mean number of active queries
    per episode. Best SS and U values are boldfaced.}
    \label{tab:information_controls}
    \begin{tabular*}{\linewidth}{@{\extracolsep{\fill}}lrrrrrr@{}}
        \toprule
        & \multicolumn{3}{c}{Sparse}
        & \multicolumn{3}{c}{Standard} \\
        \cmidrule(lr){2-4}\cmidrule(lr){5-7}
        Variant
        & SS$\uparrow$ & U$\downarrow$ & Q
        & SS$\uparrow$ & U$\downarrow$ & Q \\
        \midrule
        MAP with matched queries
        & 70.70 & 27.73 & 0.53
        & 76.56 & 21.88 & 0.34 \\
        No queries
        & 77.73 & 2.73 & 0.00
        & 84.38 & 3.52 & 0.00 \\
        Fixed initial query
        & 76.95 & \textbf{1.56} & 1.00
        & 79.30 & \textbf{0.78} & 1.00 \\
        Query answers ignored
        & 72.66 & \textbf{1.56} & 0.53
        & 82.42 & 3.13 & 0.34 \\
        Equal-time waiting
        & 75.00 & \textbf{1.56} & 0.00
        & 82.81 & 3.13 & 0.00 \\
        \midrule
        \textbf{VERSA}
        & \textbf{89.06} & 1.95 & 0.53
        & \textbf{92.19} & 2.73 & 0.34 \\
        \bottomrule
    \end{tabular*}
\end{table}

Table~\ref{tab:information_controls} shows that VERSA achieves the
highest safe success in both conditions.
The gains over matched-query MAP support retaining multiple hypotheses
during planning.
The answer-ignored and waiting controls further show that using
query responses contributes beyond the elapsed time alone.

\subsection{Execution Dynamics}
\label{app:execution_dynamics}

Table~\ref{tab:execution_dynamics_full} compares execution mechanisms
in Retail and Airline. All four LLM baselines achieve their lowest safe
success under delayed execution. VERSA attains 94.57\% and 92.53\%
in this regime, respectively, supporting the value of anticipating
pending effects.

\begin{table}[!ht]
    \centering
    \caption{Safe success (\%) across execution mechanisms;
    higher is better. LLM baselines use Qwen2.5-7B.
    Results give equal weight to users within each stratum.
    Best values are boldfaced.}
    \label{tab:execution_dynamics_full}
    \begin{tabular*}{\linewidth}{@{\extracolsep{\fill}}lrrrrrr@{}}
        \toprule
        & \multicolumn{3}{c}{Retail}
        & \multicolumn{3}{c}{Airline} \\
        \cmidrule(lr){2-4}\cmidrule(lr){5-7}
        Method
        & Immediate & Delayed & Rollback
        & Immediate & Delayed & Rollback \\
        \midrule
        ReAct
        & 63.67 & 25.72 & 70.45
        & 85.69 & 34.27 & 67.35 \\
        ReAct+RAG
        & 54.67 & 28.99 & 63.26
        & 78.61 & 39.30 & 69.39 \\
        WebDreamer
        & 82.00 & 22.83 & 75.00
        & 90.24 & 44.91 & 77.55 \\
        RAP
        & 73.00 & 22.46 & 62.12
        & \textbf{91.85} & 44.32 & \textbf{85.71} \\
        \midrule
        \textbf{VERSA}
        & \textbf{100.00} & \textbf{94.57} & \textbf{100.00}
        & 90.13 & \textbf{92.53} & \textbf{85.71} \\
        \bottomrule
    \end{tabular*}
\end{table}


\end{document}